# Natural in form, artificial in meaning: AI writing at book scale

Sarin Nhek[1], Alessandra Biancolillo[2]*, Nicolò Defenu[1,3]

**Affiliations:**

[1]CNR-INO, Area Science Park, Basovizza, I-34149 Trieste, Italy

[2]Department of Physical and Chemical Sciences, University of L’Aquila, L’Aquila, Italy

[3]Institut für Theoretische Physik, ETH Zürich, Wolfgang-Pauli-Str. 27 Zürich, Switzerland

**Abstract:** Is there a quantitative marker of human writing? Large language models generate fluent prose, but whether they reproduce the organization of human writing at book scale remains unclear. We developed an AI writer that produces million-token texts through iterative self-conditioning and compared them with 10,000 length-matched Project Gutenberg books. The AI writer reproduces long-range statistical patterns used to distinguish human from machine writing, even under degenerate conditioning; these measures therefore cannot establish authorship. Descriptors of token usage and semantic coherence, however, do separate the two corpora: a supervised classifier trained on them distinguishes generated from natural texts. Generated texts use narrower vocabularies, repeat tokens more regularly, and revisit ideas rather than adding new material. The AI writer has learned the form of language, but not yet the way humans use words and organize meaning.

## *Long-range language structure at book scale*

Recognition of narrative works depends on the cultural, economic and emotional significance that readers, critics and markets attribute to them, including beliefs about their authorship *(1, 2, 3)*. Generative AI makes this dependence strikingly visible: readers rate the same text lower when told AI was involved *(4, 5)*, and suspected AI use has sparked controversies around successful authors *(6)*, often resting on detection software of contested reliability *(7, 8)*. We therefore ask whether artificial and human narrative differ quantitatively, and where these differences lie.

Natural language, analysed as a one-dimensional symbol sequence, exhibits structure beyond local word associations, often spanning hundreds of thousands of symbols. Unlike the exponential loss of memory expected of short-range stochastic processes *(9)*, linguistic sequences show power-law correlation decay *(10, 11, 12, 13)*, approximate $1/f^{\alpha}$ power spectra *(11, 14)*, and self-affine scaling quantified by Hurst exponents and fractal dimensions *(11, 13, 15)*. Information-theoretic analyses reveal complementary patterns of uncertainty, compressibility and mutual information across scales *(10, 12, 16)*. Reported across languages, genres and historical periods *(10, 11, 16)*, these signatures motivate a criticality-based interpretation; recursive grammars can produce power-law information decay *(17)*. Such macroscopic statistics summarize aspects of a book’s large-scale organization.

Do contemporary language models sustain this structure at book scale, and would reproducing it mean writing like a human? Two obstacles complicate the answer. Extended autoregressive generation is prone to degeneration and poor use of distant context *(18, 19, 20, 21)*. Moreover, studies establishing these signatures examine small canonical collections: ten international novels exemplified by *War and Peace (10)*, *Moby-Dick* and Grimm’s tales *(12)*, or Shakespeare’s plays, individually or pooled *(13, 14, 16)*. These references privilege stature over typicality; individual Shakespeare plays, at roughly thirty thousand tokens, are also far below book scale. A meaningful assessment therefore requires a broad corpus of typical books as reference and a direct test of the properties that separate machine from human text. Because human authors build a book through successive rounds of drafting and revision, the generation procedure should likewise proceed iteratively rather than in a single uninterrupted pass.

### ***Reference corpus and descriptor families***

We construct a statistically representative reference corpus of human writing using approximately ten thousand books from the Project Gutenberg digital library *(22)*, each longer than 100,000 tokens under a common tokenizer *(23)* applied identically to natural and generated texts. In contrast to prior work, canonical titles such as *Moby-Dick*, *Don Quixote* and *War and Peace* are retained only as recognizable waypoints, never as the reference distribution (fig. S1). On this corpus we compute complementary descriptor families, all of which view the text as a one-dimensional signal. *Scaling* descriptors — autocorrelation decay $\beta$, spectral exponent $\alpha$, and the Hurst exponent $H$ by two estimators, with the fractal dimension $D = 2 - H$ an equivalent re-expression — characterize how structure is distributed along the sequence, while *informational* descriptors (Shannon entropy $\mathcal{S}$, perplexity $PP$, Lempel–Ziv complexity $LZC$, mutual-information decay $\gamma$) characterize how uncertainty and predictive dependence are organized. Together, these form the long-range scaling/informational signatures that motivate our study and are well established in statistical-physics research on language. A third symbol-level family, *token-statistics*, includes the classical macroscopic laws of vocabulary growth (Heaps) and rank-frequency (Zipf) *(24, 25, 26)*, alongside type–token and hapax fractions, recurrence-gap statistics, and local predictability measures. We retain token-statistics as a separate analytic group because they characterize lexical usage rather than the long-range scaling/informational target, even though Heaps and Zipf are also traditional in the statistical-physics literature. Departing from the purely symbolic view, a *semantic* family computed with a separate embedding model *(27, 28)* measures semantic coherence through similarities among passage embeddings. This extends latent-semantic measures of the relatedness of adjoining text segments *(29, 30)*. We therefore report results over three descriptor groups — scaling/informational, token-statistics and semantic-coherence.

All scaling and informational descriptors vary substantially between natural books, and five of eight depend appreciably on length (fig. S1). Between 100,000 and 700,000 tokens, their fitted trends shift by 0.9–2.7 between-book standard deviations. For the remaining three — spectral exponent ($\alpha$), entropy and perplexity — shifts are only 3–11% of one standard deviation (table S1). *War and Peace* occupies an extreme position for autocorrelation decay ($\beta$), illustrating how canonical works can differ from the broader corpus. We therefore compare texts against natural reference intervals within token-length bins, avoiding confounding length with authorship.

Length-matched trajectories and natural envelopes are useful for the small scaling/informational set shown in Fig. 1; once the analysis expands to the many token-statistics and semantic features, every descriptor is instead standardized within its token-length bin for the later supervised discriminant analysis (materials and methods, sections S1.4 and S1.8).

### ***Iterative self-conditioned generation***

Our starting aim is to give an AI writer the operational means to sustain long-range coherence — in the scaling and informational sense — across an entire book, and then to ask what such a writer produces. Book-length writing can be viewed as a sequential encoding process in which a writer serializes multidimensional intent, including, for example, semantic, narrative, argumentative, stylistic, and affective dimensions, into a one-dimensional symbolic sequence that a reader reconstructs as they read. Because this serialization unfolds incrementally, each local passage must remain compatible with the developing global organization of the work: the accumulated interplay among entities, events, claims, motifs, and unresolved dependencies established by earlier passages. This leads to a practical observation: standard autoregressive continuation asks a model to extend text from a local context, whereas long-form writing is typically iterative. We therefore build the pipeline around a single large language model acting as its own agent: planning and memorising, and extending a growing book through repeated inference steps while conditioning each continuation on compact state derived from its own earlier output. Each run begins with a book contract: a plan, written by the model itself from a high-level writing specification, that fixes the premise, characters and intended arc of the book. Thereafter, every continuation prompt is assembled, depending on the conditioning mode, from the contract, the trailing local text and model-generated memory. Chunks terminate at the model’s learned end-of-sequence (EOS) cadence, so roughly one thousand iterations accumulate a one-million-token book.

Generated segments pass a surface sanitizer to remove pipeline artifacts. A length-dependent gate then compares the accumulated text against natural reference intervals and triggers regeneration for departures. Only scaling and informational descriptors enter the gate; token-statistics and semantic features play no part. Beyond 100,000 tokens, iterations requiring regeneration for any cause accounted for 4.8%, ranging from 1.3% to 8.3% across modes (table S2). The gate is activated only after 100,000 tokens, beyond the early transient, and thereafter rarely rejects a segment, serving primarily as a diagnostic boundary rather than a driver (materials and methods, section S1.5).

We generated books under five conditioning modes plus one variant: *hierarchical summaries* (contract, local text and multi-scale summaries), *extended* (adding graph memory and retrieval), *extended variant* (contract supplied only initially), *basic* (contract and local text), *Markov rolling* (local text only after initialization) and *fixed contract* (initial contract only). The 49 analysed generations span book categories and replicates, all at high sampling temperature (1.0-1.4; higher values make sampling more random) (materials and methods, sections S1.6 and S1.7). The two least-conditioned modes are degenerate by construction: Markov rolling lacks a global plan after initialization, while fixed contract lacks preceding text. Neither can relate new text to both the task and the developing book. Markov-rolling text is locally fluent but globally unorganized; fixed-contract text is openly repetitive. Modes were activated incrementally during pipeline development.

### ***Reproduced scaling and informational signatures***

At matched token scale, generated books reproduce the natural corpus’s scaling/informational structure. After a transient of roughly 100,000 tokens, descriptors enter the natural envelopes and remain there up to one million tokens (Fig. 1). Reproduction is closest for hierarchical summaries, extended and basic, which track the natural bands across length bins. The degenerate modes remain within the natural 2.5-97.5% range at nearly every descriptor and length bin. The exception is Markov rolling on both Hurst estimators: values cross the upper bound in the 500,000-800,000-token bin but return inside in the longest bin. Other departures remain within the 95% envelope: Markov rolling sits below the natural interquartile range for autocorrelation decay, entropy and perplexity and above it for Hurst estimates; fixed contract sits above it for autocorrelation decay. Memory-conditioned modes show smaller displacements on some descriptors.

A chaotic stress test at very high temperature (1.4–1.8, versus 1.0–1.4 for analysed runs), with gating disabled, retains natural-range scaling while informational descriptors, particularly entropy, perplexity and Lempel–Ziv complexity, drift outside (Fig. 1). Reproducing the classical signatures at book scale therefore requires no elaborate memory: an instruction-tuned 7-billion-parameter model in an iterative loop suffices, even under degenerate conditioning. These signatures do not identify what makes writing human: they fail to separate human from machine text directly.

To identify what does separate them, we fitted a partial least squares discriminant analysis (PLS-DA) classifier *(31, 32)* using all 44 symbol-level and semantic descriptors, with length-bin standardization and run-grouped cross-validation (materials and methods, section S1.8). Separation is nearly perfect (cross-validated AUC $0.997 \pm 0.002$): 26 of 1,047 natural books and 2 of 49 generated runs are misclassified (table S3). Standardization attenuates length effects; keeping all prefixes of a run in one fold prevents training–test leakage. This does not mean generated books are alike: conditioning modes occupy partly distinct but overlapping regions, all displaced from natural books in a consistent direction. The informative result is where discriminating weight falls: every scaling and informational descriptor has variable importance in projection (VIP) below 1, the conventional relevance threshold *(31)* (Fig. 2).

Prior statistical-physics studies have documented several such signatures in natural written language: long-range/power-law correlations and Hurst/fractal scaling *(10, 13, 15)*, spectral $1/f^{\alpha}$ behavior *(11, 14)*, and scale-dependent entropy and mutual-information behavior *(12)*. Book-scale AI writing exhibits them too: under both rich and degenerate conditioning, it reproduces the whole measured family, including perplexity and compressibility, leaving it with essentially no power to distinguish human from machine writing.

### *Token usage distinguishes AI writing*

The near-perfect separation is carried instead by the token-statistics. Among the symbol-level descriptors, 13 of the 27 token-statistics exceed the VIP > 1 relevance threshold. Here, VIP quantifies each descriptor's contribution to the discriminant model, while the offset indicates the direction and magnitude of the difference between generated and natural texts at matched length, expressed in natural interquartile units (materials and methods, section S1.8). The Heaps vocabulary-growth exponent is the strongest discriminator (VIP = 1.90, offset = −2.29), followed by the recurrence-gap median (VIP = 1.71, offset = +1.66) and mean (VIP = 1.41, offset = +0.99), vocabulary size (VIP = 1.41, offset = −1.19), the Zipf rank-frequency exponent (VIP = 1.35, offset = +1.29), short-range redundancy (VIP = 1.23, offset = +0.90), and the type–token ratio (VIP = 1.20, offset = −0.93). Hapax share also contributes to discrimination (VIP = 1.09, offset = −0.81) (Fig. 2 and table S4). The directions are consistent and interpretable. At matched length, generated books grow their vocabulary more slowly and draw on a smaller token inventory than natural books, and their tokens recur more regularly. Token recurrence in natural writing is bursty — a long-documented property of human text *(10)* — with a token appearing in tight clusters separated by long absences, so the gaps between its successive uses vary widely. The recurrence-gap statistics recover this burstiness in the natural books and show the generated books lack it: their gaps are more uniform, and tokens reappear at a more consistent spacing. Machine and human writing differ, in other words, not in the scaling/informational organization of the symbol signal, but in how tokens are used: the generated lexicon is narrower and its token recurrence less bursty than natural writing at the same scale.

### ***The organization of meaning differs***

Symbol-level descriptors are blind to meaning by construction: they characterize the sequence of tokens, not what those tokens are about. A book can therefore be locally fluent while wandering globally, as the Markov-rolling text does, or restate the same narrow content in ever-varied words, as the fixed-contract text does — in either case its token statistics can look natural while its meaning drifts or stagnates. To probe meaning directly, we embedded natural and generated texts alike with a separate embedding model *(27, 28)* — distinct from the generator, so the judgement is not circular — and computed semantic-coherence descriptors on windows spanning a few paragraphs to a few chapters: global similarity, novelty with respect to all preceding text, and local flow between adjacent windows (materials and methods, section S1.3). Here too the generated books are distinguishable: several semantic features clear the $VIP > 1$ threshold in the same discriminant, alongside the token-statistics. These include global semantic similarity at the 8k-, 40k- and 2k-window scales (VIP = 1.25, 1.16 and 1.08, respectively, all with positive offsets), as well as novelty (VIP = 1.13, offset = −0.65 interquartile units) and local flow (VIP = 1.13, offset = +0.66) at the 40k-window scale. Their direction is interpretable: generated books are more semantically self-similar and less novel than natural books — their meaning circles back on itself where natural writing keeps introducing genuinely new material (Fig. 2 and table S4). The exception is Markov rolling, whose global similarity at chapter scale is 0.76 against 0.91 to 0.93 for every other mode: it does not circle back but wanders, the signature of text that reads fluently without returning to what it established. Machine writing is thus distinguishable not only by how tokens are used, but by how meaning is organized across the book.

### ***Conditioning does not close the gap***

Richer conditioning reduces neither token-use nor semantic differences. Fig. 3 places all books in PLS-DA score space: natural books occupy the center, and the 12 canonical references fall within their distribution. Ulysses and Robinson Crusoe lie at opposite extremes but remain within the natural 95% region. Generated books instead shift toward the distribution's edge. Conditioning modes overlap away from the natural cloud while occupying partly distinct locations.

Memory-bearing modes (hierarchical summaries, extended and basic) cluster with high semantic self-similarity, opposite vocabulary growth and diversity. Fixed-contract books occupy a separate region associated with long, evenly spaced repeat gaps, but lie no closer to natural books. Markov rolling, with only local text, lies closest; its position is associated with bursty, variable gaps. Vocabulary growth and diversity point away from memory-bearing and fixed-contract modes, which show the largest vocabulary shortfalls.

The mean discriminant scores, with higher values indicating more generated-like writing, are +0.05 for natural books, +0.50 for Markov rolling, +0.74 for basic, +0.81 for fixed contract and hierarchical summaries, +0.85 for extended, and +0.91 for the extended variant. Thus, richer conditioning does not systematically move generated writing toward the natural distribution. The descriptors associated with the different regions concern token usage or semantic coherence; no scaling or informational descriptor appears among the $VIP > 1$ loading arrows shown in the biplot.

### ***Implications and outlook***

The question is no longer whether machine writing has the statistics of natural language. Our results show that it does. The question is whether it uses words and organizes meaning as human writing does, and our results show that it still does not. At the symbol level, book-scale AI writing reproduces the scaling and informational structure captured by our descriptors—many drawn from statistical physics—across all tested iterative procedures, including degenerate ones; even a chaotic, very-high-temperature run preserves natural-range statistical scaling as its informational organization drifts (Fig. 1). What still distinguishes machine from human writing operates elsewhere: in the statistics of token usage, and in the organization of meaning across the book — the latter probed across windows from paragraphs to chapters, but measured in embedding space rather than on the symbol signal. The scaling of the symbol signal is reproduced; how tokens are used and how meaning is organized are not.

Earlier studies separating machine from human text through scaling *(33, 34)* examined older architectures, single-pass generation and small canonical references. *War and Peace* — one of ten reference novels *(10)* — is itself an outlier in our corpus (fig. S1). With a broader reference, a modest contemporary model and task-matched iteration, scaling no longer distinguishes authorship; token usage and semantics do.

The methodological point generalizes beyond text: when AI models are denied the operational form a task requires — external tools for long exact computation *(35)*, explicit intermediate questions for compositional reasoning *(36)*, and here recurrent conditioning for book-length writing — the evaluation measures the mismatch, not the capability. Fair assessment of AI writing at book scale requires granting the procedure, and then asking what still differs.

Our natural reference, Project Gutenberg English, spans centuries and genres but covers one language and public-domain works, underrepresenting contemporary writing. Semantic descriptors measure coherence—similarity, novelty, and flow—not factual accuracy, narrative quality, or comprehension. All generated books come from a single generator, so how large the remaining differences are, and which descriptors carry them, may change with model scale, training, architecture or decoding practice. We also tested only one generation framework: long-context architectures *(37)*, models with very large context windows *(38)*, or multi-agent orchestration instead of the single self-conditioning agent used here may narrow or otherwise alter the gap.

One result remains unexplained: Markov rolling, among the least-conditioned generators, lies closest to natural books, while more elaborately conditioned modes lie further away (Fig. 3 and materials and methods, section S1.8). Why removing summaries, graph memory and retrieval has this effect is an open question for self-conditioned generation.

In practice, the present study calls for a two-part evaluation of book-length text. Token statistics are cheap, because they are computed from the symbol sequence alone, and they currently provide the sharpest test of whether a book is machine-written. Semantic-coherence descriptors are more costly, because they require an embedding model applied to character windows at multiple scales, but they probe how meaning is organized across a whole book, a property that the machine still struggles to imitate.

**Note added after submission:** Desai et al. (41) recently reported that frontier language models, given a single document and a zero-shot prompt, distinguish human from AI-generated text with accuracy comparable to trained detectors. The present work was first submitted for publication before their preprint appeared. Their result on human–AI discrimination is consistent with ours, since a comparable separation is already achieved by a linear discriminant on interpretable descriptors, indicating that current AI and human writing remain clearly distinguishable even by standard statistical analysis. The two analyses target complementary text segments, namely short documents such as online posts and referee reports in their case and book-length texts in ours.

**Acknowledgments:** We thank S. Chaou for technical support with computing infrastructure and system access. N.D. acknowledges interesting discussions with J. Carrasquilla, M. Salmhofer and A. Trombettoni during various stages of the project. ChatGPT and Codex (OpenAI) were used for manuscript editing, citation and formatting checks, and assistance with analysis code. The authors take full responsibility for the final manuscript and analyses.

**Funding:** This research was funded by the Swiss National Science Foundation (SNSF) grant numbers 200021–207537, 200021–236722 and by the European Union (ERC, QRL-Net, GA 101077500; CUP B53C24003760006). Views and opinions expressed are however those of the authors only and do not necessarily reflect those of the European Union or the European Research Council Executive Agency. Neither the European Union nor the granting authority can be held responsible for them.

## Author contributions

Conceptualization: ND, SN, AB

Methodology: ND, SN, AB

Investigation: SN, AB

Visualization: SN

Funding acquisition: ND

Project administration: ND

Supervision: ND, SN, AB

Writing – original draft: ND, SN, AB

Writing – review & editing: ND, SN, AB

**Data, code, and materials availability:** The natural reference corpus is drawn from the Project Gutenberg digital library *(22)*; the cached snapshot was retrieved on 29 May 2026, and a per-book manifest records each source URL, retrieval time and SHA-256 checksum. Sampling is stochastic and seeds were not fixed, so the released pipeline reproduces the generation procedure rather than the exact texts. The model checkpoints are public at the revisions cited: **Mistral-7B-Instruct-v0.3** *(39)* for generation and **gte-Qwen2-7B-instruct** *(28)* for semantic embedding.

The generation pipeline, the descriptor estimators and the analysis scripts that produced the figures and tables are available at https://github.com/sarin-the-clone/coherence, archived at 10.5281/zenodo.23749960 *(40)*. All symbol-level analyses use the deterministic **cl100k_base** encoding supplied by *tiktoken* v0.12.0 *(23)*.

**Competing interests:** The authors declare no competing interests.

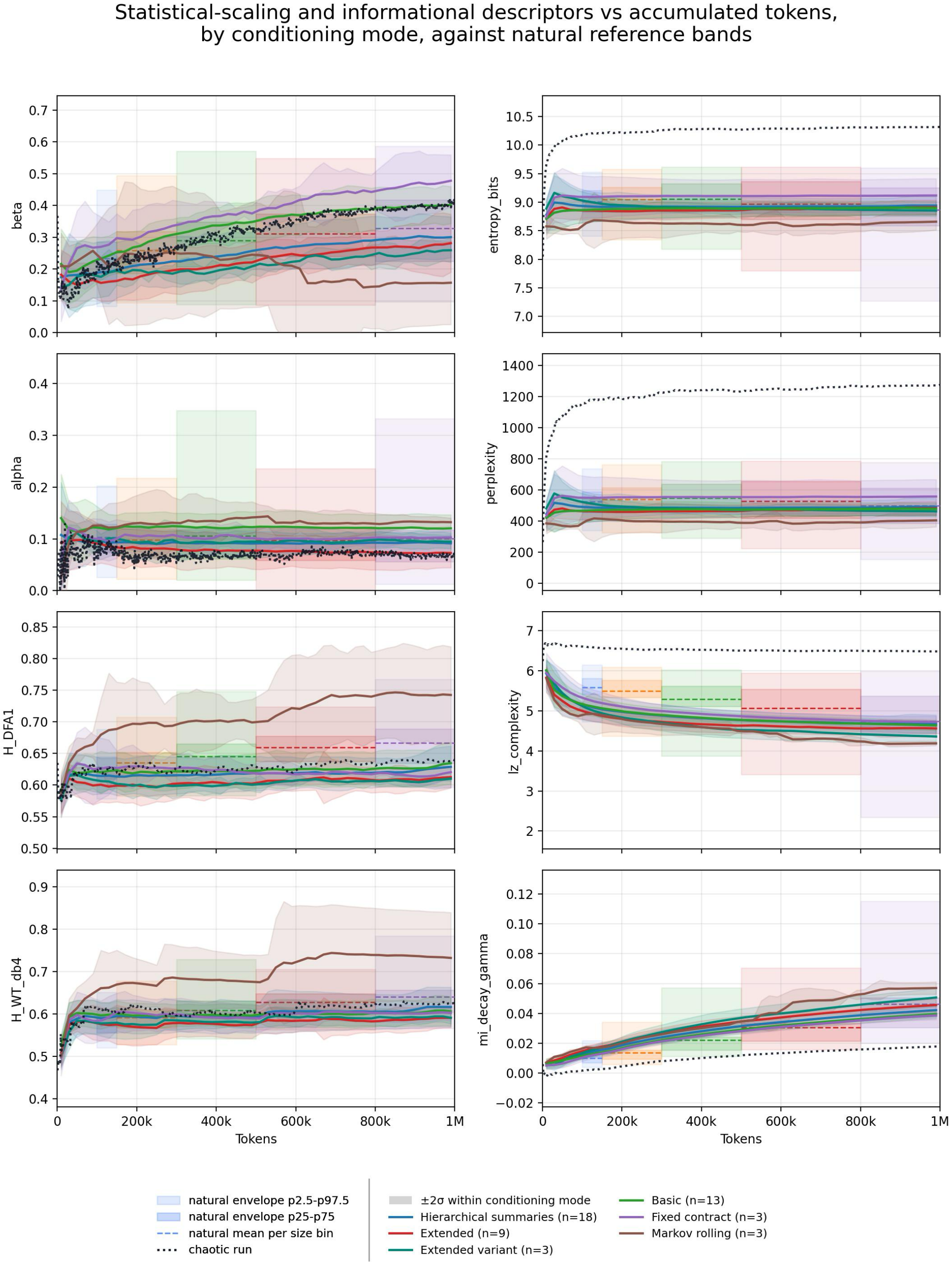

**Fig. 1 | Book-scale artificial texts reproduce natural scaling/informational coherence at matched scale.** Evolution of scaling (left column) and informational (right column) descriptors with accumulated tokens for the different conditioning modes and the chaotic stress test, compared with length-matched natural reference distributions. Shaded bands indicate the natural 25th–75th and 2.5th–97.5th percentile ranges, while coloured ribbons represent the between-run variability (mean ± 2 standard deviations). Dashed lines indicate the natural mean. Most generated trajectories remain within the natural reference range, including those obtained under degenerate conditioning.

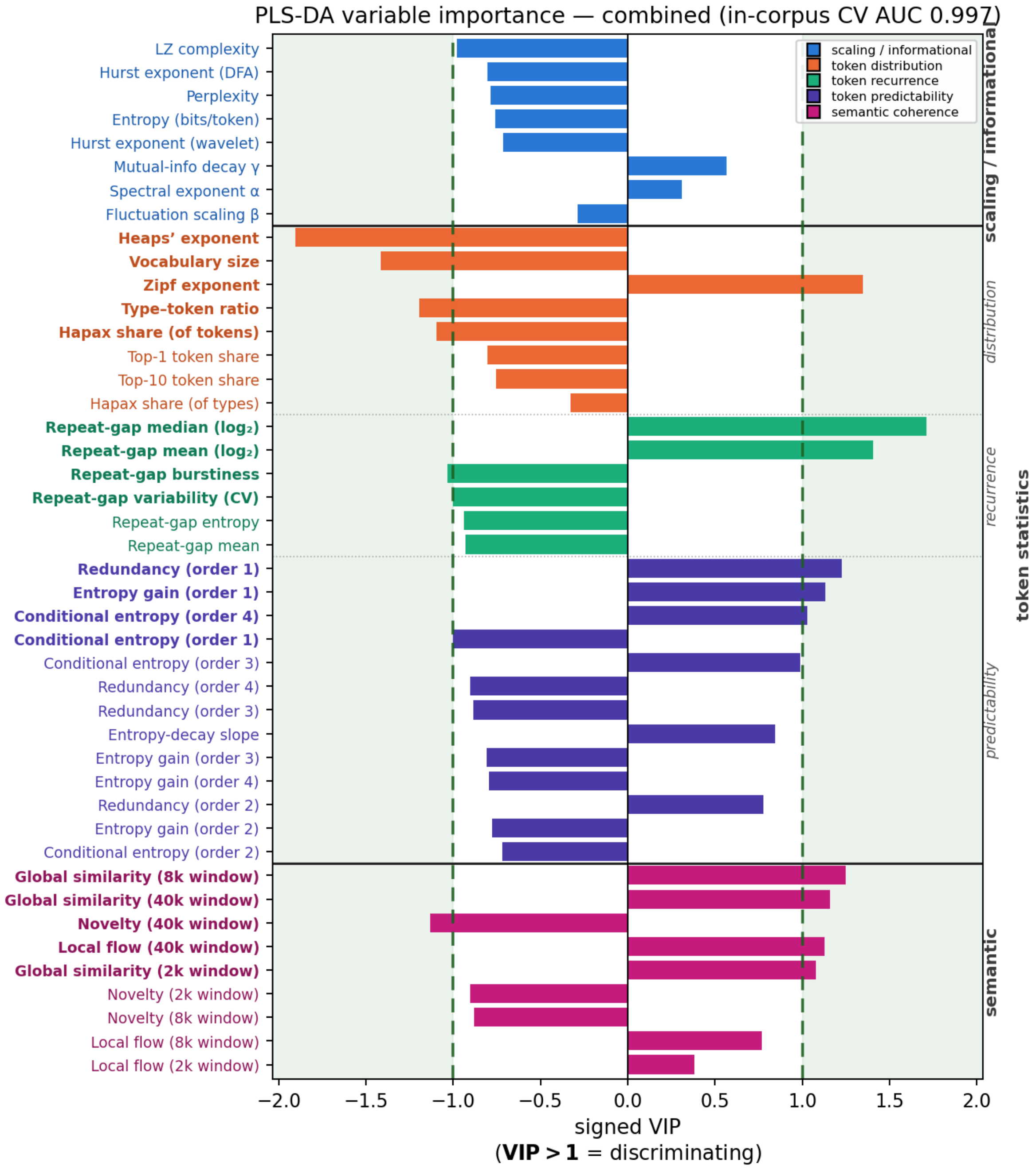

**Fig. 2 | Signed variable importance in projection** (VIP) for the 44 descriptors included in the PLS-DA model, grouped by descriptor family. Bar length indicates variable importance, while direction indicates whether the descriptor is higher (right) or lower (left) in generated texts relative to natural texts at matched length. Dashed lines indicate the VIP = 1 relevance threshold. Colours distinguish scaling/informational descriptors (blue), token distribution (orange), token recurrence (green), token predictability (violet) and semantic coherence (magenta).

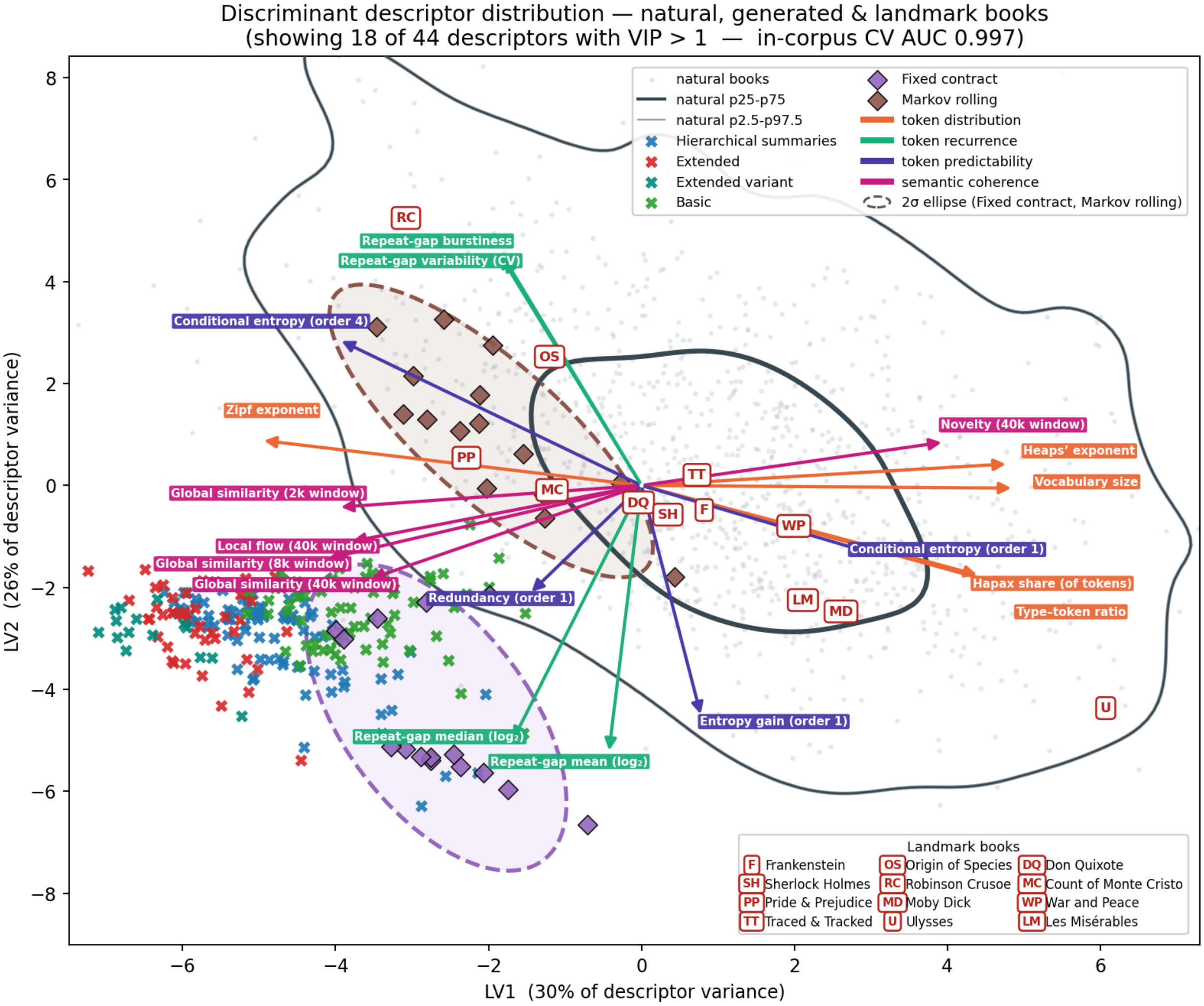

**Fig. 3 | Conditioning mode does not move generated writing toward natural writing.** PLS-DA biplot showing the first two of three fitted latent variables (LV1 and LV2, explaining 30% and 26% of descriptor variance, respectively). Natural books (grey) are shown with their central 50% and 95% density contours, alongside generated books grouped by conditioning mode and twelve labelled canonical reference books. Loading arrows represent the 18 descriptors with VIP > 1, coloured by descriptor family. Density ellipses highlight the Markov-rolling and fixed-contract modes. The biplot is descriptive; classification performance is evaluated by held-out group cross-validation using all three latent variables.

# Supplementary Materials for

# Natural in form, artificial in meaning: AI writing at book scale

Sarin Nhek, Alessandra Biancolillo, Nicolò Defenu

Corresponding author: alessandra.biancolillo@univaq.it

References are listed in the main manuscript.

## Materials and Methods

### *S1.1 Natural corpus and token representation*

The natural reference corpus comprises 10,068 books from the Project Gutenberg digital library *(22)*, each exceeding 100,000 tokens under a common tokenizer. The corpus was used only to construct empirical reference distributions; it played no role in training, fine-tuning, prompting, or otherwise adapting the generator. The cached corpus snapshot was retrieved on 29 May 2026; a per-book manifest retains source URLs, retrieval times and SHA-256 checksums. All symbol-level analyses use the deterministic cl100k_base byte-pair encoding supplied by tiktoken v0.12.0 *(23)*, applied identically to natural books and generated texts, including accumulated prefixes. This analysis encoding is distinct from the generator’s internal tokenizer, which is used only during inference. Text normalization, tokenizer configuration, and reproducibility fingerprints are described in supplementary text, section S2.1. Under this representation the mean natural book is approximately 192,000 tokens long, and the corpus includes works reaching and exceeding the one-million-token scale of the generated books.

### *S1.2 Symbol-level descriptors*

Three descriptor families are computed on the full 10,068-book corpus and on every generated text and accumulated prefix. Scaling descriptors comprise the autocorrelation decay exponent $\beta$, the low-frequency spectral exponent $\alpha$, Hurst exponents estimated by detrended fluctuation analysis *(42)* and by discrete wavelet transform *(43)*, and the derived fractal dimension $D$, which is recorded but not entered separately into the discriminant. The Hurst exponent depends on the estimation method, so it is computed three ways — detrended fluctuation, discrete wavelet, and a centered detrended moving average *(44)* — and the first two are reported as a check that the scaling behaviour is not an artifact of a single estimator, though one would suffice to characterize it; the moving-average estimate is more variable across accumulated prefixes and is not reported (supplementary text, section S2.2.1). Informational descriptors comprise token Shannon entropy $\mathcal{S}$ *(45)*, perplexity $PP = 2^{\mathcal{S}}$, normalized Lempel–Ziv complexity *(46, 47)*, and the mutual-information decay exponent $\gamma$ *(12)*, estimated from lagged mutual information after token IDs are mapped to 4,096 hash bins; the scale of $\mathcal{S}$ and its dependence on conditioning order are set out in supplementary text, section S2.2.5. Token-statistics descriptors fall into three sub-families: token distribution — vocabulary-growth (Heaps) and rank-frequency (Zipf) exponents, vocabulary size, type–token ratio, hapax fractions and top-token concentrations; token recurrence — the mean repeat gap, the mean and median $\log_2$ repeat gaps, the coefficient of variation and burstiness of the raw gaps, and the entropy of their dyadic log bins; and token predictability — finite-context conditional entropies with the redundancy, entropy gain and entropy slope derived from them. Estimator definitions, fitted ranges, and implementation details are given in supplementary text, section S2.2.

### ***S1.3 Semantic-coherence descriptors***

Semantic descriptors were computed with a separate embedding model, the **gte-Qwen2-7B-instruct** checkpoint *(27, 28)*, distinct from the generator and from the analysis tokenizer. Passages are embedded by last-token pooling of the final hidden states followed by L2 normalization, so cosine similarity measures semantic closeness in a space shared by natural and generated texts. Each text is partitioned into non-overlapping character-defined windows at three scales, from a few paragraphs to a few chapters; windows longer than 1,024 characters are embedded hierarchically by averaging sub-window embeddings. From the matrix of pairwise window similarities at each scale we retain global similarity (mean off-diagonal similarity), novelty (one minus the maximum similarity of each window to all preceding windows), and local flow (mean adjacent-window similarity). Because embedding full books is compute-intensive, semantic descriptors cover a size-stratified subset of 1,064 natural books — approximately 280 in each of the three shorter length bins and all available books in the two longest bins (142 and 65) — yielding roughly one thousand books across the bins. Analyses combining semantic and symbol-level features are restricted to the 1,047 natural books with all families available. Full definitions are given in supplementary text, section S2.3.

### ***S1.4 Size matching***

Natural and generated texts are compared within the same five token-length bins throughout (100,000-150,000, 150,000-300,000, 300,000-500,000, 500,000-800,000 and above 800,000 tokens; supplementary text, section S2.2.3), but the natural distribution within a bin is used in two ways. For containment — the gate during generation, and the reference bands of Fig. 1 — a text is compared against the 2.5th-97.5th percentile interval of the natural books in its bin, which asks whether it lies inside the natural range at its own size. For discrimination, each feature is instead centred on the natural median of its bin and scaled by that bin’s interquartile range (IQR) (see section S1.8), which strongly attenuates the dependence of each descriptor’s centre and spread on book length, so that length contributes little to the separation between classes. We bin rather than regress out a fitted length trend because the trend has no single form across descriptors — logarithmic in length for the scaling descriptors, quadratic in log-length for the informational ones, and negligible for three of the eight (fig. S1) — so one parametric correction would suit some descriptors and distort others.

### ***S1.5 Generation, sanitization and gating***

Every text segment was generated by the **Mistral-7B-Instruct-v0.3** checkpoint *(39, 48)*, unmodified, on a single NVIDIA RTX PRO 6000 Blackwell Server Edition GPU (96 GB); a complete book is the product of the iterative pipeline that assembles these segments, not of a single generation call. Each run begins from a high-level writing specification from which the model generates its own book contract; generation then proceeds as a write-and-refresh loop in which, depending on the conditioning mode, a fixed continuation template is filled with the contract, the most recent text and memory fields derived from the model’s own output.

Segment lengths were subject to a per-iteration cap. In exploratory runs with caps of 4,096 and 8,192 tokens, the continuation template converted the cap into an attainable requested length, so generation was driven toward the cap rather than stopping at the model’s own termination point; padding continuations that had already resolved produced descriptor drift in which the scaling and informational families moved together, and frequent gate engagement. A permissive per-iteration cap of 16,384 new tokens was therefore set as a ceiling reached only if the model does not terminate first; in practice it was never approached, and Mistral normally emitted EOS after roughly one thousand tokens. In these EOS-terminated runs, the scaling and informational trajectories decoupled rather than drifting together.

When a run reaches the final approximately ten per cent of its target length, closure instructions encourage resolution of story arcs rather than truncation, although prefixes are by definition truncated.

Generated chunks undergo surface sanitization before any evaluation: a first pass removes leading chat-style markers and brief preambles, and a heuristic contamination check triggers a prompt-based minimal-edit repair when leaked instructions, JSON, code blocks or similar aberrant character strings are detected, with clean text left unchanged and no content added. The metric-based gate compares descriptors of the candidate accumulated text — not of the isolated segment — against the 2.5th–97.5th percentile intervals of natural books in the corresponding length bin, and permits up to five generation attempts from the same conditioning state. The gate was introduced during exploration as a corrective scaffold on the natural scaling/informational envelopes, and tested seven descriptors — $\beta$, $\alpha$, the detrended-fluctuation Hurst exponent, entropy, perplexity, Lempel-Ziv complexity and mutual-information decay — the descriptors computed at that time; the centered detrended moving average *(44)* — more locally volatile — and the wavelet estimator were recorded but not gated, a single Hurst estimator sufficing for the gate. The token-statistics and semantic descriptors were added only afterward, once the scaling and informational families proved non-discriminating, and were not retrofitted into the gate because the texts already existed. The gate therefore never saw them. Engaging rarely after the early transient, gating functioned as a diagnostic boundary rather than a driver (supplementary text, sections S2.5–S2.8).

### ***S1.6 Conditioning modes***

Each continuation is conditioned on state the model generates from its own accepted output. In the terms of cognitive architectures for language agents *(49)*, this state comprises working memory (the trailing local text), episodic memory (running summaries of the accepted text at chunk, episode and book scales, together with passages recovered by vector retrieval) and semantic memory (a graph of the entities and relations extracted from the text so far); a persistent book contract, generated at initialization, fixes the premise, characters and intended arc. All are produced by the same model that writes the book — summaries and graph relations come from prompting it to compress or structure its own text — with no external store or auxiliary model.

The five modes reinject graded subsets of this state at each iteration. Hierarchical summaries supplies the contract, the local text and the multi-scale summaries; extended adds the relational graph and retrieved passages; basic keeps only the contract and local text; Markov rolling conditions on the local text alone after the first iteration; and fixed contract retains only the contract. A variant of the extended mode supplying the contract at the first generation only produced similar trajectories and is not treated separately. Component definitions and the prompt-assembly notation are given in supplementary text, sections S2.5–S2.7.

### ***S1.7 Generated corpus***

The main grid comprises 36 hierarchical-summaries runs: six initial categories (cyberpunk, historical fiction, general fiction, biography, romance drama, science book), three independent replicates, and two sampling-temperature regimes (low, greater than 0.6 and up to 0.9; high, greater than 1.0 and up to 1.4), each run targeting approximately one million analysis tokens. Sampling temperature rescales the next-token distribution before a token is drawn from it: values above 1 flatten the distribution and make generation more random; values below 1 sharpen it toward the most probable tokens.

The remaining modes add 28 high-temperature runs (basic 13, extended 9, Markov rolling 3, fixed contract 3), for 64 book-scale generations in total, plus three runs of the extended variant. All analyses reported here use the high-temperature runs — the 18 high-temperature runs of the main grid together with the 28 ablation runs and the extended variant — as only this regime covers every conditioning mode. The 18 low-temperature runs, which exist only for hierarchical summaries, are catalogued here but excluded from the comparisons reported in Main.

Exploratory low-temperature runs showed larger departures from the natural means for informational descriptors than for scaling descriptors. This difference indicates that the two families respond differently to sampling temperature. Only the high-temperature regime covered all conditioning modes and was used for the comparisons reported in Main.

A separate chaotic stress test (temperature 1.4–1.8, gating disabled) was extended to approximately four million tokens, of which Fig. 1 shows the first million — the range of the other runs — to keep their trajectories legible. Semantic-coherence descriptors were computed for all high-temperature runs and their accumulated prefixes.

The per-mode counts are unequal because the modes were implemented and activated incrementally as the pipeline developed: an initial batch of runs intended as the extended mode was executed before graph-memory injection and retrieval chunk-index alignment were fully active, and rerun once this was identified and corrected. The counts therefore reflect the order in which components became available and the compute they consumed rather than a pre-registered design; we accordingly treat the mode comparison as a catalogue of completed runs rather than a balanced factorial ablation. The full run catalogue is given in supplementary text, section S2.9.

### ***S1.8 Discriminant analysis***

Natural-versus-generated discrimination uses a single partial least squares discriminant analysis (PLS-DA) classifier *(31, 32)* over all 44 descriptors — the symbol-level families together with the nine semantic features (global similarity, novelty, and local flow at three window scales) — with three latent variables, a deliberately small number for a two-class problem. PLS-DA treats the binary natural/generated label as a response and constructs latent variables — linear combinations of the descriptors — chosen to maximize covariance with it. The resulting scores are used to distinguish the classes, and each descriptor’s contribution is summarized by its variable importance in projection (VIP).

Features are standardized within token-length bins before fitting. In each bin the median and interquartile range of the natural books define a robust centre and scale, and every sample — natural book, generated book or accumulated prefix — enters as $(x - \text{median})/\text{IQR}$ against the statistics of its own bin. Because the transform is defined by the natural books of a bin and applied unchanged to generated texts of that same bin, any dependence on book length is strongly reduced, so it contributes little to the separation between classes.

The analysis includes 1,047 natural books and 245 generated samples: each high-temperature run (all conditioning modes and the extended variant) enters at five size-matched lengths — four length-bin truncations and the full text — spanning approximately 100,000 to 1,000,000 tokens. Performance is estimated by five-fold stratified group cross-validation: stratification preserves the class ratio in every fold, and grouping confines all prefixes of a run to a single fold, so no run contributes to both training and validation and the nested prefixes of one book cannot leak across the split. For run-level scoring, the five held-out prefix scores are averaged: they are correlated observations of one book rather than independent books, so this gives each generated run equal weight and measures separability across the sampled book lengths.

The model reaches a cross-validated area under the ROC curve of 0.997 ± 0.002 and a balanced accuracy of 0.968 ± 0.038, which averages the two class-specific recall rates and thus gives the classes equal weight despite their unequal sample sizes; pooling predictions from the held-out folds, the run-level confusion matrix (table S3) misclassifies 26 of 1,047 natural books and 2 of 49 generated runs. The biplot (Fig. 3) and VIP plot (Fig. 2) are descriptive outputs of a model fitted to all samples; the performance estimates come only from the held-out folds.

Feature relevance is quantified by variable importance in projection, $\mathrm{VIP}_j = \sqrt{p \sum_a \tilde{w}_{ja}^2 \, \mathrm{SSY}_a / \sum_a \mathrm{SSY}_a}$, where $\tilde{w}_{ja}$ is the normalized weight of feature $j$ on latent variable $a$, $\mathrm{SSY}_a$ the response sum of squares explained by that variable, and $p$ the number of features. VIP above 1 marks an above-average contribution and is the conventional relevance threshold; it ranks descriptors by their contribution to the fitted model rather than testing them for statistical significance *(31)*. Direction is given by the matched-size offset — the mean of the standardized generated values — which expresses the displacement of the generated class from the natural median of its own length bin in interquartile units. In the VIP figure, each descriptor’s VIP is assigned the sign of its offset — a signed VIP whose magnitude is the importance and whose sign is the direction of the difference, negative where the generated class falls below the natural median (Fig. 2).

# Supplementary Text

This Supplement provides extended estimator definitions, implementation details, and supporting analytical notes for the corpus construction, descriptor computation, iterative generation procedure, gating logic, semantic-coherence metrics, and multivariate analyses described in the main text.

## ***S2.1 Natural corpus and symbolic representation***

Materials and methods (section S1.1) define the source corpus, tokenizer, inclusion threshold, and length-binned reference intervals. The corpus cache was retrieved from Project Gutenberg on 29 May 2026; a per-book manifest retains each source URL, retrieval time, and SHA-256 checksum *(22)*.

Tokenization used the deterministic **cl100k_base** byte-pair encoding supplied by *tiktoken* v0.12.0 *(23)*. Its versioned registry fixes the **cl100k_base** mergeable-ranks asset at the following SHA-256:

**223921b76ee99bde995b7ff738513eef100fb51d18c93597a113bcffe865b2a7**

Before encoding, raw text was normalized to Unicode NFKC form and repeated whitespace was collapsed. Punctuation marks in the set [.,!?;:] were separated by spaces during normalization. Case and digits were preserved, the normalized text was encoded as a continuous stream without first splitting it into words or sentences, and the token IDs returned by the encoder were used directly as the symbolic sequence for descriptor computation. The tokenizer metadata recorded the backend, package version, vocabulary size, encoding name, preprocessing flags, and a hash fingerprint of this configuration for reproducibility. The encoding is deterministic: a given normalized string always maps to the same token sequence, so this configuration reproduces the analysis tokens exactly.

Canonical works serve as recognizable waypoints, spanning a wide range of lengths under the shared **cl100k_base** analysis tokenizer (table S5). All twelve are labelled, keyed by their initials, in both the discriminant biplot (Fig. 3) and the length-dependence panels (fig. S1). These markers are shown for orientation and carry no weight in any reference interval or in the discriminant.

Individual Shakespeare plays fall below the 100,000-token inclusion threshold and are therefore excluded from both the reference corpus and the canonical waypoints.

## ***S2.2 Descriptor estimators and benchmark construction***

### *S2.2.1 Scaling descriptors*

Let $x_t$ be the integer ID of the $t$-th analysis token, for $t = 1, \ldots, n$, where $n$ is the sequence length; let $\bar{x} = n^{-1} \sum_{t=1}^{n} x_t$; and let $z_t = x_t - \bar{x}$ be the mean-centered sequence used for correlation, spectral, and scaling estimates. For the positive integer lag $\tau \in \{1, \ldots, n-1\}$, the normalized lagged autocorrelation function is:

$$\mathcal{C}(\tau) = \frac{\sum_{t=1}^{n-\tau} z_t \, z_{t+\tau}}{\sum_{t=1}^{n} z_t^2} \tag{S1}$$

The autocorrelation decay exponent $\beta$ is estimated from the scaling relation $\mathcal{C}(\tau) \propto \tau^{-\beta}$. The fitted range includes positive autocorrelation values over lags up to 2,000 tokens, or the longest available positive-lag range when shorter. We fit $\log \mathcal{C}(\tau)$ against $\log \tau$ and define $\beta$ as the negative slope.

With one sample per token, the positive discrete Fourier frequencies are $f_k = k/n$ cycles per token, for $k = 1, \ldots, \lfloor n/2 \rfloor$, and $\mathrm{i} = \sqrt{-1}$. The spectral exponent $\alpha$ is estimated from the corresponding power spectral density:

$$\Phi(f_k) = \left| \sum_{t=1}^{n} z_t \, e^{-2\pi \mathrm{i} f_k t} \right|^2 \tag{S2}$$

Here $f$ in the fitted relation denotes a retained Fourier frequency $f_k$. The fit is restricted to the low-frequency band corresponding to approximately 0.1-10% of the positive frequency range. We fit the scaling relation $\Phi(f) \propto f^{-\alpha}$ in log-log coordinates and define $\alpha$ as the negative slope.

Three Hurst estimators are computed; two are reported and only one is gated. The primary estimator is detrended fluctuation analysis of order 1 ($H_{\mathrm{DFA1}}$), the only one used by the metric gate and the one from which the fractal dimension is derived. The mean-centered sequence is integrated to the cumulative profile $Y(t) = \sum_{i=1}^{t} z_i$, the profile is partitioned into non-overlapping windows of length $L$, a first-order polynomial trend is fitted and removed within each window, and the residual root-mean-square fluctuation $F(L)$ is pooled across windows. $H_{\mathrm{DFA1}}$ is the slope of the $\log F(L)$ versus $\log L$ regression *(42)*.

The centered detrended moving average ($H_{\mathrm{DMA}}$) is computed but neither gated nor reported. It replaces the within-window polynomial fit with a centered moving-average trend: for each odd window length $L = 2q + 1$, where $q = (L - 1)/2$,

$$\tilde{Y}_L(t) = \frac{1}{L} \sum_{j=-q}^{q} Y(t + j) \tag{S3}$$

with fluctuation

$$F(L) = \sqrt{\left\langle \left( Y(t) - \tilde{Y}_L(t) \right)^2 \right\rangle_t} \tag{S4}$$

Here $\langle \cdot \rangle_t$ denotes the mean over valid positions $t = q + 1, \ldots, n - q$. Window lengths are logarithmically spaced and extend up to one quarter of the sequence length, and $H_{\mathrm{DMA}}$ is estimated from $F(L) \propto L^{H_{\mathrm{DMA}}}$. Moving-average detrending avoids the choice of a polynomial detrending order that $H_{\mathrm{DFA1}}$ requires, so it cannot be sensitive to that choice — the reason it was the initial estimator for gating; it proved more locally volatile across successive prefixes, however, and $H_{\mathrm{DFA1}}$ was adopted in its place for both gating and reporting *(44)*.

The second reported estimator, a multiresolution cross-check, is the wavelet-based Hurst exponent $H_{\mathrm{WT_db4}}$, estimated using the discrete wavelet transform with the Daubechies 4 (db4) wavelet. The mean-centered sequence is integrated, and the root-mean-square of the detail coefficients $d_j$ at each decomposition level $j$ (corresponding to scale $s = 2^j$) is computed. The global wavelet Hurst exponent is estimated from the scaling relation:

$$\sqrt{\left\langle d_j^2 \right\rangle} \propto s^{H_{\mathrm{WT_db4}} + 0.5} \tag{S5}$$

Here $\langle \cdot \rangle$ denotes the mean over detail coefficients at level $j$; the exponent is estimated by a log-log regression over the valid scales *(43)*.

The fractal dimension $D$ is computed from the reported Hurst descriptor as $D = 2 - H_{\mathrm{DFA1}}$ *(9, 50)*.

### *S2.2.2 Informational descriptors*

Let $p(w)$ denote the empirical frequency of token type $w$ in a text. Shannon entropy is:

$$\mathcal{S} = -\sum_{w} p(w) \log_2 p(w) \tag{S6}$$

and perplexity is $PP = 2^{\mathcal{S}}$ *(45)*.

Lempel-Ziv complexity is computed with an LZ76 parsing procedure *(46, 47)*. If $C_{\mathrm{LZ}}(n)$ is the number of parsed components in a sequence of length $n$, the normalized value used for comparison is:

$$LZC = \frac{C_{\mathrm{LZ}}(n)}{n/\log_2(n+1)} \tag{S7}$$

The mutual-information decay exponent $\gamma$ is estimated from lagged empirical joint distributions. To make lagged joint histograms tractable at book scale, token IDs are mapped to 4,096 hash bins before estimating mutual information. For each lag $\tau$, mutual information is computed from the empirical joint distribution of pairs $(x_t, x_{t+\tau})$ as:

$$\mathcal{I}(\tau) = \sum_{u,v} p_\tau(u,v) \log_2 \left[ \frac{p_\tau(u,v)}{p_\tau(u) p_\tau(v)} \right] \tag{S8}$$

Lags are sampled on a logarithmic grid with 48 points, with an adaptive upper lag bounded by the available sequence length and capped at 50,000 tokens. We fit the scaling relation $\mathcal{I}(\tau) \propto \tau^{-\gamma}$ using positive mutual-information values and define $\gamma$ as the negative log-log slope.

### *S2.2.3 Length dependence and length-binned natural reference intervals*

The need for matched-scale comparison is assessed directly from the natural corpus. table S1 reports, for each scaling/informational descriptor, the change in the fitted trend between 100,000 and 700,000 tokens ($\Delta$), the between-book standard deviation over the corpus (SD), their ratio, and the coefficient of determination of the fit.

The ratio $|\Delta|$/SD, rather than $R^2$, determines whether comparisons must be length-matched: it expresses the length-driven shift relative to the variation among books. For $\gamma$, $H_{\mathrm{WT}}$, $LZC$, $H_{\mathrm{DFA}}$, and $\beta$, that shift is comparable to or larger than the entire spread, so matched-scale comparison is necessary. For $\alpha$, entropy and perplexity it is 3–11% of one standard deviation, and length matching has little effect on the comparison. $R^2$ remains modest for every descriptor because the between-book scatter is large relative to the trend and the length distribution is strongly skewed toward the short end of the range; with $n = 10{,}068$ books, all eight fits are nominally significant, including the curvature of the three flat descriptors, which is real but immaterial at this scale.

This observed length dependence motivates the reference bins. Natural books are therefore grouped into five token-length bins: 100k–150k, 150k–300k, 300k–500k, 500k–800k, and greater than 800k tokens. The same bins are used for the metric gate during generation, for the reference bands of the descriptor figures, and for the per-bin standardization of the discriminant. For each descriptor and each bin, the natural benchmark interval is the empirical 2.5th–97.5th percentile range of natural-book values. These are descriptive empirical intervals, not fitted theoretical confidence intervals. Generated trajectories are evaluated by computing the same descriptors on the accumulated generated text at successive token counts and comparing the results with the corresponding length-binned natural intervals. Descriptors are recomputed on the full accumulated prefix at each evaluation point rather than on individual generation chunks (which averaged around 1,000 tokens per iteration). For visualization in Fig. 1, natural trends and percentile bands are displayed using the token-count binning shown in that figure.

#### *S2.2.4 Token-statistics descriptors*

These descriptors treat the analysis-token sequence $x_1, \ldots, x_n$ as a stream of symbols. The multivariate analyses use the 27 descriptors specified in table S6. All entropies use base-2 logarithms; raw diagnostics and chunk-context fields are not primary multivariate features.

Let $V$ be the number of distinct token types, let $f_1 \geq \cdots \geq f_V$ be their counts in descending order, and let $V_1 = \sum_{r=1}^{V} \mathbf{1}(f_r = 1)$ be the number of hapax types. For recurrence, each non-first occurrence of token $x_t$ contributes the successive-repeat gap $g_t = t - \max\{s < t : x_s = x_t\}$; $G$ is the multiset of these gaps, $m = |G|$, and $\mu$ and $\sigma$ are its mean and population standard deviation. For predictability, $\mathcal{S}_0 = -\sum_w p(w) \log_2 p(w)$ is the single-token entropy, using the same definition as $\mathcal{S}$ in S2.2.2. At order $k \geq 1$, $\mathcal{S}_k = \mathcal{S}(x_t \mid x_{t-k}, \ldots, x_{t-1}) = -\sum_{u,w} p(u, w) \log_2 p(w \mid u)$ is the unsmoothed plug-in conditional entropy from overlapping windows of $k + 1$ tokens, where $u$ is the preceding $k$-token context. The Zipf and Heaps exponents use standard rank-frequency and vocabulary-growth formulations *(24, 25, 26)*.

For Heaps’ law, $m_j$ are up to 32 rounded, deduplicated log-spaced prefix lengths from $\min(1{,}000, n)$ to $n$, with $n$ included. Both fitted exponents require at least three valid points; the signed Zipf slope and both fit $R^2$ values are diagnostics only. The repeat-gap entropy uses dyadic bins $[2^{\ell}, 2^{\ell+1})$, and the repeat rate is omitted because $m/n = 1 - V/n$, exactly the complement of the type-token ratio. Burstiness is a signed transformation of the coefficient of variation: bursty gaps give $B > 0$, Poisson-like gaps $B \approx 0$, and regular gaps $B < 0$.

Order-zero token entropy is represented once, in the informational descriptor family of S2.2.2. The redundancy, entropy-gain, and slope descriptors are dependent transforms of the same $\mathcal{S}_0, \ldots, \mathcal{S}_4$ curve, rather than independent entropy measurements. The fourth-order entropy difference and fractional reduction are not included separately because they duplicate the retained order-four entropy gain and redundancy. High-order context counting is performed retrospectively rather than during generation.

#### *S2.2.5 Entropy scale and context dependence*

The token entropy $\mathcal{S}$ of S2.2.2 is an order-zero quantity: it is computed from the marginal frequencies of token types and conditions on nothing. Two properties fix its scale. First, the alphabet is the **cl100k_base** token vocabulary — of order $10^5$ types, an entropy ceiling near 16.6 bits — not a character or word inventory. Second, no context enters. Across the natural corpus $\mathcal{S}$ averages 9.02 bits per analysis token (table S7).

This entropy value is therefore not directly comparable with the much smaller per-symbol entropies of English reported in the classical literature, which are computed over an alphabet of a few tens of characters and, more importantly, condition on extended preceding context *(51)*. On our own corpus and alphabet, conditioning sharply reduces the estimated entropy: the finite-context conditional entropies of S2.2.4 fall from 9.02 bits at order zero to 0.35 bits at order four (table S7). Because one **cl100k_base** token spans several characters, an order-four token context covers substantially more text than a four-character context, so an order-four value below classical character-level asymptotes is expected rather than anomalous. The high order-zero entropy reflects alphabet size and the absence of conditioning; it is not evidence that the corpus is unusually unpredictable, and it is the conditional entropies and their derived measures, not $\mathcal{S}$ itself, that respond to context.

## ***S2.3 Semantic coherence metrics***

The descriptors in S2.2 treat each book as a one-dimensional symbolic sequence and probe its statistical and informational structure; by construction they are insensitive to meaning, so natural-like values of these descriptors do not by themselves certify that a text is organized like a natural book at the level of meaning. To probe meaning directly, we add an embedding-based semantic-coherence analysis that places natural and generated texts in a common meaning space and is computed identically for both.

### *S2.3.1 Semantic embedding model*

Semantic descriptors were computed with a separate embedding model, distinct from the generator and from the analysis tokenizer: the **gte-Qwen2-7B-instruct** checkpoint *(27, 28)*, a Qwen2-based 7-billion-parameter embedding model. The cited revision is pinned by commit hash. It maps an arbitrary passage to a single vector: the final hidden states are read out, last-real-token pooling is applied (appropriate for a decoder-only backbone), and the result is L2-normalized, so that the cosine similarity of two passage embeddings measures their semantic closeness. Because the same model embeds both natural books and generated text, the two occupy a common semantic space, independent of the **cl100k_base** analysis tokenizer used for the symbol-level descriptors. The embedding model is used only for read-out: it is not fine-tuned and plays no role in generation or gating.

Because embedding full texts at book scale is compute-intensive, semantic descriptors were computed on a subset of approximately 1,064 natural books (drawn across the length bins), whereas the scaling, informational, and token-statistics descriptors use the full ~10,068-book corpus (S2.1). Analyses that combine semantic and symbol-level descriptors are therefore restricted to the ~1,047 natural books for which all descriptor families are available.

### *S2.3.2 Multi-scale character windows*

Each text is partitioned into non-overlapping windows whose length is fixed in characters, so the windowing is tokenizer-agnostic. Three scales are used (table S8), spanning roughly a few paragraphs to a couple of chapters; token and word counts are approximate.

To keep every passage within a short, fully attended context, any window longer than a 1,024-character sub-window is split into sub-windows of at most 1,024 characters; each sub-window is embedded and the window embedding is the L2-normalized mean of its sub-window embeddings (hierarchical pooling). This prevents truncation at the larger scales while keeping the embedding model’s effective input short and uniform across scales.

#### *S2.3.3 Similarity-matrix descriptors*

At each scale, let $e_1, \ldots, e_n$ denote the L2-normalized embeddings of the $n$ windows in reading order, and let $\mathbf{Q}$ be the cosine-similarity matrix, with $Q_{ij} = e_i^\top e_j$. From $\mathbf{Q}$ we derive a small set of scalar descriptors, reported separately for each scale.

*Global similarity* is the mean off-diagonal similarity,

$$\text{global similarity} = \frac{1}{n(n-1)} \sum_{i \neq j} Q_{ij}, \tag{S9}$$

a measure of how tightly the whole text concentrates in meaning space. For each window $i > 1$ we define its *novelty* relative to all earlier windows,

$$\text{novelty}_i = 1 - \max_{j<i} Q_{ij}, \tag{S10}$$

and its mean similarity to the past, $1/i \sum_{j<i} Q_{ij}$. We report the mean novelty over positions (*narrative novelty*) together with its final value as a stagnation signal, and likewise the mean and final mean-similarity-to-past as a convergence/redundancy signal. *Local flow* is the mean similarity between adjacent windows,

$$\text{flow} = \frac{1}{n-1} \sum_{i=2}^{n} Q_{i,i-1}, \tag{S11}$$

capturing local semantic continuity from one window to the next.

These descriptors are computed identically on natural books and on generated texts at each of the three scales, yielding a multi-scale semantic-descriptor vector per text. They support scale-matched comparison against the natural corpus at each scale. Of the scalars defined here, the discriminant uses global similarity, novelty and local flow at each scale — nine features in all; the mean-similarity-to-past and final-value signals are computed but not used in it.

### *S2.4 Language model and runtime*

The main generator was Mistral 7B — the **Mistral-7B-Instruct-v0.3** checkpoint — a 7.3-billion-parameter Transformer language model with a 32k-token context window *(39, 48)*. The cited revision is pinned by commit hash.

The replicated Mistral runs were executed on a single NVIDIA RTX PRO 6000 Blackwell Server Edition GPU (96 GB). In this setup, producing a single one-million-token book, including intermediate metric estimation, required approximately 10-15 hours.

### *S2.5 Iterative conditioning protocol*

Sections S2.5 and S2.6 provide a compact formal notation for the generation protocol and its conditioning variants. This notation is intended to make the update structure explicit; it is necessarily more abstract than the implementation narrative in materials and methods, section S1.5.

Across S2.5–S2.7, CoALA terminology is used as an organizational mapping, not as a claim that the system implements a complete CoALA agent *(49)*. The prompt-facing state, including $L_n$ and any components rendered into $A_n$, functions as working memory. Retained segments, their summaries, and the retrieval archive function as episodic memory; the entity–relation graph functions as narrative-specific semantic memory; and the fixed templates and code implement procedural memory. The initial-condition block $I_0$ is a task and goal specification, rather than a separate memory type.

At token level, generation remains standard autoregressive language modeling. Let $\theta$ denote the fixed parameters of the pretrained language model. For a token sequence $Y = (y_1, \ldots, y_T)$, the model defines:

$$P_\theta(Y) = \prod_{\tau=1}^{T} P_\theta\,(y_\tau \mid y_{<\tau}) \tag{S12}$$

The iterative conditioning protocol does not modify this token-level factorization or the model weights. Instead, it modifies the conditioning prompt supplied to the model between generated text segments. Thus $Y$ denotes an ordinary token sequence for the language-model factorization. The index $\tau$ is used for token positions within a sequence. A symbol $y_\tau$ denotes an individual token; $u_n$ denotes the token sequence emitted during the $n$-th generated segment; $\tilde{u}_n$ denotes the rendered character sequence corresponding to $u_n$; and $U_n$ denotes the accumulated rendered text after $n$ retained updates.

Strictly, $P_\theta$ is defined over tokens, whereas implementation quantities such as prompt text, suffixes, and stored summaries are rendered character strings or structured text records. For readability, the notation below sometimes moves between these token-level and rendered-text representations without introducing a separate map at every occurrence. In the notation below, uppercase letters denote composite text blocks or memory states, whereas lowercase symbols denote generated segments, tokens, summaries, excerpts, or embeddings. The main symbols are introduced as they appear.

Formally, for one generated segment,

$$u_n = \left(y_1^{(n)}, \ldots, y_{m_n}^{(n)}\right), \qquad \tilde{u}_n = \mathcal{R}_{\text{text}}(u_n) = \left(\alpha_1^{(n)}, \ldots, \alpha_{q_n}^{(n)}\right) \tag{S13}$$

where $m_n$ is the token length of the generated segment and $q_n$ is the character length of its rendered form. The token length $m_n$ is not fixed: generation stops when the model emits EOS or when the configured token cap is reached. The map $\mathcal{R}_{\text{text}}$ is the token-to-text rendering map that converts a generated token sequence into the text string stored and used by the prompt-building pipeline. The accumulated generated text is then

$$U_n = \tilde{u}_1 \| \tilde{u}_2 \| \cdots \| \tilde{u}_n = \left(\alpha_1, \ldots, \alpha_{N_n}\right) \tag{S14}$$

where $\|$ denotes text concatenation, $\alpha_i$ denotes the $i$-th character of the accumulated rendered text, and $N_n$ is the character length of $U_n$.

To condition each continuation on selected information from the accumulated text, prompts are assembled from subsets of the available components. Below, $A_n$ denotes the assembled prompt for whichever conditioning mode is being considered.

Conditioned on $A_n$, generation of the next segment remains token-wise autoregressive. If the next generated segment is $u_{n+1} = \left(y_1^{(n+1)}, \ldots, y_{m_{n+1}}^{(n+1)}\right)$, then $m_{n+1}$ denotes the stopping length of that segment, determined by EOS emission or, if EOS is not emitted earlier, by the configured token cap. Its joint probability under the prompt can be written as:

$$P_\theta(u_{n+1} \mid A_n) = \prod_{\tau=1}^{m_{n+1}} P_\theta\left(y_\tau^{(n+1)} \mid y_{<\tau}^{(n+1)}, A_n\right) \tag{S15}$$

Operationally, the model samples one token at a time:

$$y_\tau^{(n+1)} \sim P_\theta\left(\cdot \mid y_{<\tau}^{(n+1)}, A_n\right), \quad \tau = 1, \ldots, m_{n+1} \tag{S16}$$

The generated segment $u_{n+1}$ is the finite block of tokens produced by this sequential sampling process, ending when the model emits EOS or when the configured token cap is reached.

Before the continuation loop begins, an initialization prompt asks the same model to self-generate a book contract from the genre, theme, and tone. The run also uses a persistent identity or persona instruction, such as “You are a novelist continuing a story” or “You are an expert science writer”, matched to the initialized writing task. We collect the contract and identity/persona into a single initial-condition block, $I_0$. For example, $I_0$ can specify the premise, setting or topic, point of view, major characters or argument structure, recurring motifs, pacing constraints, intended ending direction, and writing role.

The basic-mode prompt, which is the foreground protocol for the ablation series, is:

$$A_n^{\text{basic}} = I_0 \| L_n \| T_n \tag{S17}$$

Here $I_0$ is the initial-condition block, $L_n$ is the previous-text field, and $T_n$ is deterministic template text. In the basic mode, $A_n = A_n^{\text{basic}}$. In the implemented template, the contract component of $I_0$ fills the “STORY CONTRACT” slot, $L_n$ fills the “PREVIOUS TEXT” slot, and $T_n$ supplies the fixed continuation directives. In the hierarchical-summaries and extended modes, additional memory fields are inserted into the “CONTEXT” slot as described below.

The previous-text field, $L_n$, is the trailing suffix of the rendered rolling text buffer, not of the token sequence itself:

$$L_n = \text{suffix}_{b_L}(U_n) = \left(\alpha_{\max(1, N_n - b_L + 1)}, \ldots, \alpha_{N_n}\right) \tag{S18}$$

where $b_L$ is the local-context budget. In the implementation this suffix is taken over characters rather than analysis tokens, with newest text retained when the buffer is trimmed; conceptually, it provides the immediate local continuation point from the end of the retained text.

The template text $T_n$ denotes the remaining deterministic instruction text in the hard-coded continuation template. It includes the requested length range derived from the generation cap, prose-only and no-prompt-leakage rules, style instructions, and a deterministic short instruction selected by iteration index from a fixed list to encourage local variation in pacing, setting, perspective, vocabulary, or sentence rhythm. The subscript $n$ is used because the deterministic instruction text can depend on generation progress. Near the end of a run, a conditional ending instruction is added to guide the remaining text toward an ending, asking the model to close open arcs rather than introduce new ones. Apart from this progress-dependent cue, $T_n$ carries little evolving content; it is included for prompt hygiene and task framing, but it is not model-generated memory.

After sanitization, a segment is selected for retention and appended to the accumulated text to form $U_{n+1}$. At the infrequent iterations when gate assessment is engaged, selection follows that assessment: the retained segment is an accepted candidate or, if no viable candidate passes the gate, the lowest-distance fallback candidate (S2.8). The local context and hierarchical summaries are then updated from the retained segment before the following prompt is assembled.

## ***S2.6 Long-term memory components beyond the basic protocol***

The basic mode uses only the initial-condition block, the rolling local suffix, and deterministic template text. The hierarchical-summaries mode adds compressed episodic memory to this scaffold; the extended mode also adds narrative-specific semantic memory and retrieval from the episodic archive. When these components are rendered into $A_n$, they become part of the active working-memory state.

### *S2.6.1 Episodic summary records*

The first additional component is an episodic-memory record built from model-generated summaries of retained generated text. For each retained generated segment, a segment summary is produced by prompting the same language model with a fixed segment-summary template, denoted $T_{\text{seg}}$:

$$s_n^{\text{seg}} \sim P_\theta\left(\cdot \mid u_n, T_{\text{seg}}\right) \tag{S19}$$

Here $T_{\text{seg}}$ is the implementation prompt that asks the model to convert the retained segment into a structured JSON summary containing main events, characters, places, objects, and concepts. No separate summarization model is trained or used. Lowercase $s$ denotes stored summary objects. The exception is $s_n^{\text{recent}}$, which is not a newly generated summary but a deterministic concatenation of stored segment summaries, ordered from newest to oldest and rendered into the prompt:

$$s_n^{\text{recent}} = s_n^{\text{seg}} \| \cdots \| s_{\max(1, n-K_{\text{recent}}+1)}^{\text{seg}}, \quad K_{\text{recent}} = 3 \tag{S20}$$

Higher-level summary objects are produced by the same language model under distinct prompts. With episodic interval $K_{\text{episode}} = 5$, an episodic summary object is generated only at trigger iterations $n \in \{K_{\text{episode}}, 2K_{\text{episode}}, 3K_{\text{episode}}, \ldots\}$, i.e. after every fifth retained segment. At those iterations, the model compresses the most recent five segment-summary objects, not $s_n^{\text{recent}}$:

$$\begin{gathered} s_n^{\text{episode}} \sim P_\theta\left(\cdot \mid s_n^{\text{seg}}, \ldots, s_{n-K_{\text{episode}}+1}^{\text{seg}}, T_{\text{episode}}\right), \\ n \in \{K_{\text{episode}}, 2K_{\text{episode}}, \ldots\}, \quad K_{\text{episode}} = 5 \end{gathered} \tag{S21}$$

Because the first episodic update occurs only after $K_{\text{episode}}$ segment summaries have been stored, no boundary correction is needed in Eq. (S21). By contrast, $s_n^{\text{recent}}$ is rendered at every iteration, including the first iterations before the recent window is full, which is why Eq. (S20) includes the lower-index boundary. The global summary is updated incrementally from the latest available episodic summary and the previous global summary:

$$s_n^{\text{global}} \sim P_\theta\left(\cdot \mid s_{n'}^{\text{episode}}, s_{n-1}^{\text{global}}, T_{\text{global}}\right), \quad n' \leq n \tag{S22}$$

where $n'$ is the most recent episode-trigger iteration at which an episodic summary was generated.

### *S2.6.2 Rendered episodic-memory field*

Lowercase $s$ denotes a stored episodic-memory record, whereas uppercase $S$ denotes the corresponding prompt-rendered section, including headings, selected fields, and formatting. The term $S_n^{\text{global}}$ denotes the global section derived from $s_n^{\text{global}}$, a compact account of the book so far. The term $S_n^{\text{episode}}$ denotes the episodic section derived from the latest available $s_{n'}^{\text{episode}}$, with fields for narrative arc, major transitions, emotional shift, and unresolved elements. The term $S_n^{\text{recent}}$ denotes the recent section derived from $s_n^{\text{recent}}$ and is also used to render active local context such as characters and setting. The episodic-memory field $M_n$ used in the hierarchical-summaries mode is assembled by concatenating these rendered summary sections:

$$M_n = S_n^{\text{global}} \| S_n^{\text{episode}} \| S_n^{\text{recent}} \tag{S23}$$

with omitted terms when the corresponding section is empty. Thus, the prompt can include a compact global account of the book so far, episode-level momentum, and local event detail.

For generation, this state is rendered into natural-language sections such as “Story So Far”, “Recent Plot Developments”, “Active Characters”, “Current Setting”, “Narrative Arc”, and “Unresolved Threads”. These sections are all derived from retained generated text and model-generated summaries. The hierarchical-summaries mode therefore adds an explicit hierarchical memory field to the basic contract-and-local-context prompt.

### *S2.6.3 Narrative-semantic graph and episodic retrieval context*

The extended mode further adds a narrative-semantic graph and vector-based retrieval from the episodic archive to the hierarchical-summary field. The additional rendered context can be written as:

$$M_n^{\text{ext}} = M_n \| G_n \| R_n \tag{S24}$$

where $M_n$ is the episodic-memory field defined in Eq. (S23), $G_n$ is the rendered narrative-semantic-memory context, and $R_n$ is the rendered episodic-retrieval context. In the extended protocol, this additional rendered context is inserted into the prompt alongside the basic-mode components.

The narrative-semantic-memory context is derived from an auxiliary continuity record:

$$G_n = (V_n, E_n) \tag{S25}$$

where $V_n$ is the set of plain-text node records for extracted entities or event-like items, including characters, places, objects, concepts, and event threads, and $E_n$ is the set of plain-text edge records for relations such as co-occurrence, appearance in a place, involvement in an event, or mention of an object or concept. Characters, places, objects, and concepts are registered as nodes with frequency and recency counters; repeated labels are merged case-insensitively, and the graph is pruned to remain compact. The graph is updated from the segment-summary record, using its extracted entity and event fields:

$$G_{n+1} = \text{GraphUpdate}\left(G_n, s_{n+1}^{\text{seg}}\right) \tag{S26}$$

Vector-based retrieval maintains an archive of earlier generated segments:

$$X_n = \left\{\left(j, b_j, h_j\right)\right\}_{j=1}^{n} \tag{S27}$$

where $b_j$ is a compact boundary passage from the rendered segment $\mathcal{R}_{\text{text}}(u_j)$, retaining text from the beginning and/or end of the segment. The map $f_\theta$ denotes the hidden-state embedding readout from the same language model used for generation, so $h_j = f_\theta(b_j)$ is the embedding of that passage. Before generating segment $u_{n+1}$, the current-context embedding is computed in the same way, $h_n^{\text{cur}} = f_\theta(L_n)$. Retrieval selects the set of $K_{\text{retrieve}}$ eligible archive entries with maximal summed cosine similarity:

$$J_n = \arg\max_{\substack{J \subseteq \{1,\ldots,n-r\} \\ |J| = K_{\text{retrieve}}}} \sum_{j \in J} \cos\left(h_n^{\text{cur}}, h_j\right), \quad K_{\text{retrieve}} = 2 \tag{S28}$$

In plain terms, $J_n$ is the index set of the $K_{\text{retrieve}}$ most similar earlier segments, after excluding the most recent $r$ segments from retrieval. In the implementation used here, $r = 3$. The rendered retrieval context is:

$$R_n = \left\{\rho\left(b_j\right) : j \in J_n\right\} \tag{S29}$$

where $\rho$ renders the selected boundary passage for insertion into the prompt. This retrieved text is inserted into the conditioning context as prose rather than as a latent vector.

### *S2.7 Conditioning modes and ablation comparisons*

We distinguish conditioning modes by which components are reinjected into the prompt at each iteration. The mode names describe the experimental intervention; the CoALA terms identify the corresponding memory components. The initial-condition block $I_0$ contains the book contract and identity/persona instruction. In most modes $I_0$ is reinjected at each iteration; the exception is the Markov-rolling mode, where $I_0$ is used only to initialize the first generation and subsequent iterations use only the rolling suffix.

The modes are:

- **Basic:** components $I_0$, $L_n$, and $T_n$, as in Eq. (S17). This supplies active working state and fixed procedural instructions, but no added episodic or semantic memory.
- **Hierarchical summaries:** components $I_0$, $L_n$, $T_n$, and $M_n$, where $M_n$ is defined in Eq. (S23). This adds the compressed episodic-memory field to the basic-mode prompt.
- **Extended:** components $I_0$, $L_n$, $T_n$, $M_n$, $G_n$, and $R_n$, with the additional extended context defined in Eq. (S24). This adds the narrative-semantic graph and retrieved episodic passages to the hierarchical-summaries prompt.
- **Markov rolling:** first iteration component $I_0$; subsequent iterations use $L_n$ only. After initialization, its working state is limited to the rolling suffix and it supplies no added long-term memory.
- **Fixed contract:** component $I_0$ only. This retains the fixed task and goal specification across iterations, with neither rolling working state nor added long-term memory.

The basic mode is the foreground protocol for the ablation series; the hierarchical-summaries mode adds episodic memory, and the extended mode adds narrative-semantic memory and episodic retrieval, while the Markov-rolling and fixed-contract modes reduce the available working and long-term memory further.

After correcting graph-memory injection and chunk-index alignment in retrieval, additional runs were performed with the extended protocol. These runs provide a post hoc ablation of the auxiliary graph-memory and retrieval components with respect to the measured coherence descriptors. This comparison does not test all possible effects of those components on semantic continuity, callbacks, entity consistency, or reader-facing narrative quality. A further variant of the extended mode, in which the initial-condition block $I_0$ is supplied only at the first generation rather than reinjected at every iteration, was also generated. Its runs are included in the discriminant as a robustness check (materials and methods, section S1.8), but it is not treated as one of the five primary conditioning modes.

### ***S2.8 Sanitization and metric-based gating***

Generated segments were first passed through surface cleanup before metric evaluation. A lightweight prefix-removal pass stripped common chat-style markers from the beginning of the output, such as “Assistant:”, “Here is the story:”, or brief preambles like “I will continue…”. If a heuristic contamination check detected leaked instructions, JSON, code blocks, assistant markers, or similar artifacts, a prompt-based sanitizer asked the same model to make minimal corrections under the current book contract, with instructions to leave clean text unchanged and not to add new content. We denote the sanitized rendered segment by $\tilde{u}_{n+1}^{\text{san}}$.

The admissible region for gating consists of descriptor-specific intervals defined by the natural-book 2.5th-97.5th percentile range in the corresponding length bin. Seven descriptors are gated: $\beta$, $\alpha$, $H_{\text{DFA1}}$, entropy, perplexity, Lempel-Ziv complexity and mutual-information decay. No token-statistics or semantic descriptor is gated, and $H_{\text{DMA}}$ and $H_{\text{WT_db4}}$ are recorded but not gated (S2.2.1). At an eligible iteration, the evaluated object is the candidate accumulated text, not the isolated generated segment: the candidate accumulated prefix $U_{n+1}^{\text{cand}} = U_n \| \tilde{u}_{n+1}^{\text{san}}$ was formed by appending the sanitized segment to the retained text, and descriptors were recomputed on this accumulated prefix. When one or more descriptors fell outside the interval box, up to five generation attempts were permitted from the same pre-append conditioning state.

To help the model escape local degeneracy during these attempts, sampling constraints were progressively relaxed: temperature scaled linearly from the lower to the upper bound of the regime, nucleus sampling was relaxed toward 1.0, and repetition penalties were increased. By the fourth attempt, an additional high-entropy discontinuity instruction was injected. If no viable attempt passed the gate, the fallback candidate was selected by the smallest summed distance from the violated interval boundaries across gated descriptors, normalized by the corresponding natural-book standard deviation when available and with an additional fixed penalty for repetitive patterns. Metric gating was engaged infrequently after the early transient. Occasional later gate crossings can still occur when the $H_{\text{DFA1}}$ estimate is numerically unstable.

In exploratory runs with lower per-iteration caps of 4,096 and 8,192 generated tokens, these caps were still several times larger than the model’s usual EOS-terminated chunk length. However, EOS handling was effectively bypassed by the generation setup: the continuation template converted the cap into an attainable requested word range, and generation was driven toward the lower cap rather than stopping much earlier at the model’s usual EOS cadence. This produced padding and artificial descriptor drift after the continuation had naturally resolved. The final runs therefore used a higher per-iteration cap of 16,384 generated tokens. This cap functioned as a permissive ceiling rather than an achieved length, because generation stopped earlier when the model emitted an EOS token. Under this setting, chunks typically ended at approximately 900 tokens, reducing the length pressure observed in the lower-cap exploratory runs.

### ***S2.9 Generated runs***

Conditioning modes were added incrementally and the number of runs differs across modes, so the generated corpus is not a balanced factorial design. We therefore catalogue the runs rather than describe a single design of experiments.

All runs shared the same generator and pipeline: the **Mistral-7B-Instruct-v0.3** checkpoint with a 16,384-token per-iteration cap (chunks terminated by the model’s learned EOS behavior at approximately 900 tokens), a target length of approximately 1,000,000 analysis tokens, identical instruction templates and sanitization, and the same metric-based gating rules (S2.8). Replicates within a condition differed only through sampling stochasticity and the model-generated planning state. Sampling temperature was grouped into a low regime (greater than 0.6 and up to 0.9) and a high regime (greater than 1.0 and up to 1.4).

The runs were:

- **Hierarchical-summaries grid — 36 runs.** Six initial categories (cyberpunk, historical fiction, general fiction, biography, romance drama, and science book), each generated in three independent replicates in both the low- and high-temperature regimes ($6 \times 3 \times 2 = 36$). For display, historical and general fiction are merged into a single Fiction group, giving six Fiction replicates per temperature regime. This grid underlies the main-text descriptor trajectories.
- **Conditioning-mode ablation — 28 runs (high temperature).** Additional runs were generated under the four remaining modes of S2.7, to test how much of the natural-like descriptor and semantic behavior survives as conditioning is removed or augmented: basic (13), extended (9), Markov rolling (3), and fixed contract (3). Together with the 18 high-temperature hierarchical-summaries runs, these complete a five-mode comparison at high temperature.
- **Total: 64 generation runs** across the five conditioning modes. All analyses reported in the main text use the 46 high-temperature runs (hierarchical summaries 18, basic 13, extended 9, Markov rolling 3, fixed contract 3) together with the extended variant; the 18 low-temperature runs are catalogued here but not analysed.
- **Semantic coherence.** The semantic-coherence metrics of S2.3 were computed on all high-temperature runs and their accumulated prefixes, excluding the low-temperature runs — the 46 across the five modes (hierarchical summaries 18, basic 13, extended 9, Markov rolling 3, fixed contract 3) together with the three extended-variant runs, 49 in all.
- **Chaotic stress test — 1 run.** A single very-high-temperature run (temperature range 1.4 to 1.8) with gating disabled, extended to approximately 4,000,000 tokens, used to probe the dissociation between scaling and informational descriptors under strong stochastic perturbation.

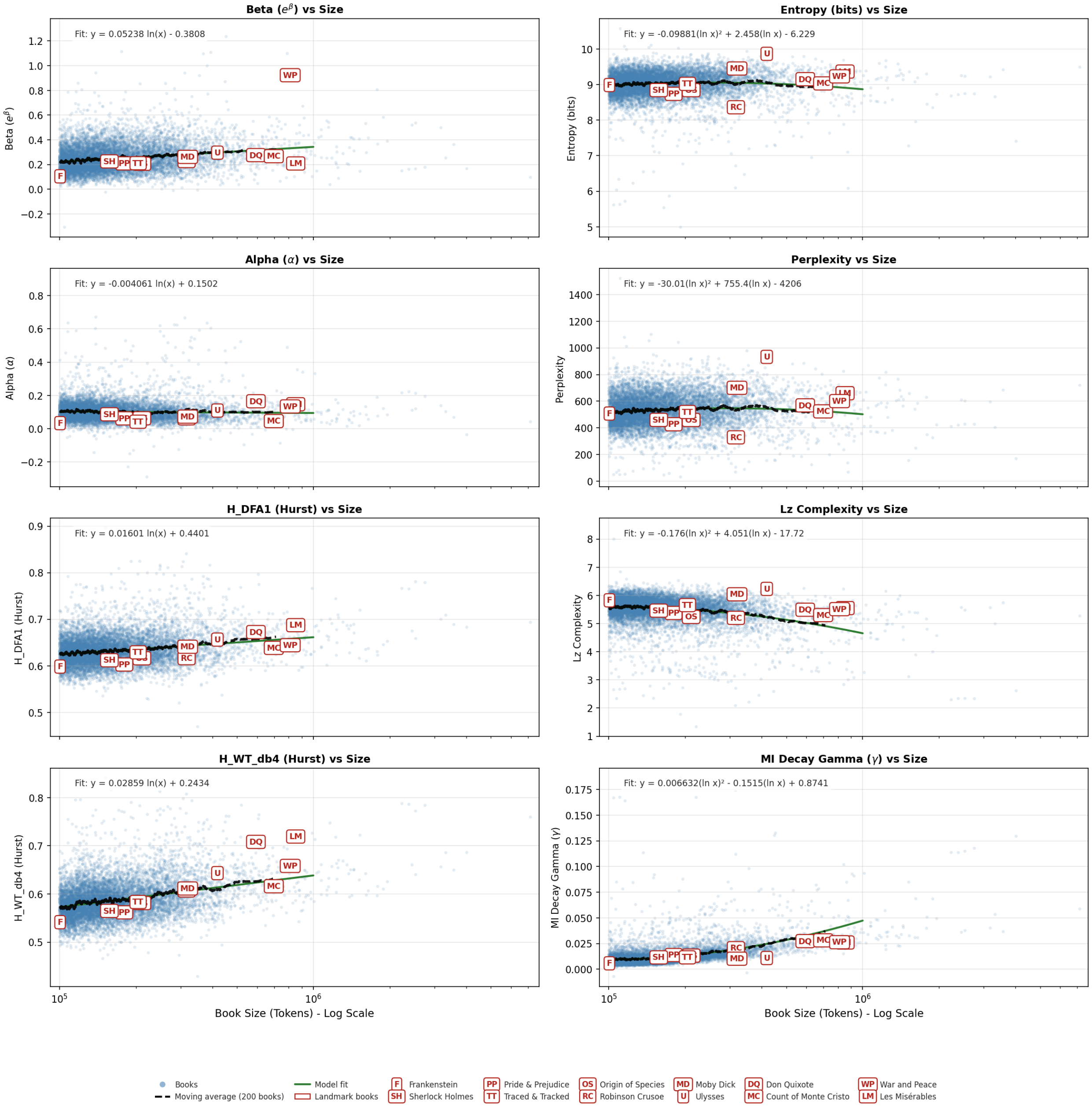

**Fig. S1 | The natural reference corpus and its length dependence.** Scaling (left column) and informational (right column) descriptors plotted against book length (logarithmic scale) for 10,068 natural books. Points represent individual books, black dashed lines show moving averages over 200-book windows, and green lines indicate fitted trends over the supported data range. Red markers identify twelve canonical landmark works, also shown in Fig. 3. Length dependence is quantified as the fitted change between 100,000 and 700,000 tokens divided by the between-book standard deviation (table S1).

**Table S1 | Length dependence of the scaling/informational descriptors across the 10,068-book natural corpus.**

| Descriptor | Family | Fitted form | $\Delta$ (100k→700k) | SD | $\lvert\Delta\rvert$/SD | $R^2$ |
|---|---|---|---|---|---|---|
| $\gamma$, mutual-information decay | informational | quadratic in $\ln$ | +0.0265 | 0.0097 | 2.73 | 0.286 |
| $H_{\mathrm{WT}}$, wavelet Hurst | scaling | linear in $\ln$ | +0.0601 | 0.0380 | 1.58 | 0.105 |
| $LZC$, Lempel-Ziv complexity | informational | quadratic in $\ln$ | -0.606 | 0.443 | 1.37 | 0.073 |
| $H_{\mathrm{DFA}}$, detrended-fluctuation Hurst | scaling | linear in $\ln$ | +0.0352 | 0.0316 | 1.11 | 0.050 |
| $\beta$, autocorrelation decay | scaling | linear in $\ln$ | +0.0984 | 0.106 | 0.93 | 0.042 |
| $PP$, perplexity | informational | quadratic in $\ln$ | +12.1 | 111.6 | 0.11 | 0.008 |
| $\mathcal{S}$, entropy (bits) | informational | quadratic in $\ln$ | -0.0236 | 0.337 | 0.07 | 0.006 |
| $\alpha$, spectral exponent | scaling | linear in $\ln$ | -0.0018 | 0.0570 | 0.03 | 0.001 |

**Table S2 | Recorded iteration failure rate by conditioning mode** beyond 100,000 cumulative tokens. An iteration is flagged as failed when its number of generation attempts exceeds one; each iteration is counted once, regardless of the number of attempts. Failure causes were not distinguished individually. Because regeneration could follow either statistical-gate violations or other rejection conditions, the reported failure frequencies provide upper bounds on the frequency of metric-gate-triggered regeneration.

| Conditioning | Failed iterations | Recorded iterations | Failure rate |
|---|---|---|---|
| Hierarchical summaries | 885 | 18,075 | 4.90% |
| Extended | 762 | 9,172 | 8.31% |
| Basic | 136 | 10,640 | 1.28% |
| Fixed contract | 120 | 2,241 | 5.35% |
| Markov rolling | 84 | 1,514 | 5.55% |
| Total | 1,987 | 41,642 | 4.77% |

**Table S3 | Run-level cross-validated confusion matrix of the discriminant.** Pooled out-of-fold predictions of the PLS-DA classifier at fold-specific thresholds, with each generated run scored by the mean of its five held-out prefixes and each natural book scored individually (sensitivity 0.959, specificity 0.975).

| | **Predicted natural** | **Predicted generated** |
|---|---|---|
| **Actual natural** ($n = 1{,}047$) | 1,021 | 26 |
| **Actual generated** ($n = 49$) | 2 | 47 |

**Table S4 | Signed mean offsets of generated texts relative to matched-length natural references, grouped by descriptor family.** The offsets quantify the magnitude and direction of the average differences between generated and natural texts for each descriptor. Descriptor values are centred on the median of natural texts and scaled by their interquartile range within the corresponding length bin, then averaged across generated prefixes. Positive offsets indicate higher descriptor values in generated texts, whereas negative offsets indicate lower values. Within each family, descriptors are ordered by decreasing VIP, as in Fig. 2. Descriptors with VIP > 1 are shown in bold.

| Descriptor family | Descriptor | Signed offset (natural IQRs) |
| --- | --- | --- |
| Scaling/informational | LZ complexity | −1.098 |
| | Hurst exponent (DFA) | −0.474 |
| | Perplexity | −0.385 |
| | Entropy (bits/token) | −0.417 |
| | Hurst exponent (wavelet) | −0.079 |
| | Mutual-information decay exponent $\gamma$ | +0.855 |
| | Spectral exponent $\alpha$ | +0.178 |
| | Autocorrelation-decay exponent $\beta$ | −0.091 |
| Token distribution | **Heaps’ exponent** | **−2.289** |
| | **Vocabulary size** | **−1.190** |
| | **Zipf exponent** | **+1.292** |
| | **Type–token ratio** | **−0.930** |
| | **Hapax share (of tokens)** | **−0.805** |
| | Top-1 token share | −0.334 |
| | Top-10 token share | −0.150 |
| | Hapax share (of types) | −0.320 |
| Token recurrence | **Repeat-gap median ($\log_2$)** | **+1.661** |
| | **Repeat-gap mean ($\log_2$)** | **+0.990** |
| | **Repeat-gap burstiness** | **−0.201** |
| | **Repeat-gap variability (CV)** | **−0.176** |
| | Repeat-gap log-bin entropy | −0.891 |
| | Repeat-gap mean | −0.673 |
| Token predictability | **Redundancy (order 1)** | **+0.901** |
| | **Entropy gain (order 1)** | **+0.472** |
| | **Conditional entropy (order 4)** | **+1.051** |
| | **Conditional entropy (order 1)** | **−1.197** |
| | Conditional entropy (order 3) | +0.759 |
| | Redundancy (order 4) | −1.006 |
| | Redundancy (order 3) | −0.708 |
| | Entropy-decay slope | +0.760 |
| | Entropy gain (order 3) | −0.542 |
| | Entropy gain (order 4) | −0.595 |
| | Redundancy (order 2) | +0.042 |
| | Entropy gain (order 2) | −0.209 |
| | Conditional entropy (order 2) | −0.319 |
| Semantic | **Global similarity (8k-character window)** | **+0.822** |
| | **Global similarity (40k-character window)** | **+0.750** |
| | **Novelty (40k-character window)** | **−0.653** |
| | **Local flow (40k-character window)** | **+0.656** |
| | **Global similarity (2k-character window)** | **+0.712** |
| | Novelty (2k-character window) | −0.019 |
| | Novelty (8k-character window) | −0.448 |
| | Local flow (8k-character window) | +0.584 |
| | Local flow (2k-character window) | +0.103 |

**Table S5 | Canonical landmark works and their lengths.** Full-work length in analysis tokens (**cl100k_base**) of the twelve canonical works labelled in the discriminant biplot (Fig. 3). Landmarks are orientation waypoints, not part of the reference corpus; all twelve nevertheless exceed its 100,000-token inclusion threshold.

| Landmark | Analysis tokens | Landmark | Analysis tokens |
| --- | --- | --- | --- |
| *Les Misérables* | 851,982 | *Robinson Crusoe* | 316,731 |
| *War and Peace* | 810,692 | *On the Origin of Species* | 211,107 |
| *The Count of Monte Cristo* | 698,422 | *Traced and Tracked* | 204,045 |
| *Don Quixote* | 593,869 | *Pride and Prejudice* | 180,015 |
| *Ulysses* | 418,889 | *The Return of Sherlock Holmes* | 157,285 |
| *Moby-Dick* | 319,841 | *Frankenstein* | 100,541 |

**Table S6 | Retained token-statistics descriptors and their formulations.** The 27 token-statistics descriptors included in the multivariate analyses.

| Descriptor | Formulation |
| --- | --- |
| **Token distribution (8 descriptors)** | |
| Vocabulary size | $V = \lvert\{x_t : 1 \le t \le n\}\rvert$. |
| Type-token ratio | $V/n$. |
| Hapax share of types | $V_1/V$. |
| Hapax share of tokens | $V_1/n$. |
| Top-1 token share | $f_1/n$. |
| Top-10 token share | $\sum_{r=1}^{\min(10,V)} f_r / n$. |
| Zipf exponent | Fit $\log_{10} f_r = a_{\mathrm{Z}} - \zeta \log_{10} r$ by unweighted ordinary least squares over types with $f_r \ge 2$; report $\zeta$*(25)*. |
| Heaps exponent | Let $V(m_j)$ be the vocabulary in the first $m_j$ tokens. Fit $\log_{10} V(m_j) = a_{\mathrm{Hp}} + \eta \log_{10} m_j$ by unweighted ordinary least squares; report $\eta$*(24, 26)*. |
| **Token recurrence (6 descriptors)** | |
| Mean repeat gap | $\mu = m^{-1} \sum_{g \in G} g$. |
| Mean log repeat gap | $m^{-1} \sum_{g \in G} \log_2 g$. |
| Median log repeat gap | $\mathrm{median}_{g \in G}(\log_2 g)$. |
| Repeat-gap variability (CV) | $CV = \sigma/\mu$. |
| Repeat-gap burstiness | $B = (\sigma - \mu)/(\sigma + \mu)$*(52)*. |
| Repeat-gap log-bin entropy | With $q_\ell = m^{-1} \#\{g \in G : \lfloor \log_2 g \rfloor = \ell\}$, $-\sum_\ell q_\ell \log_2 q_\ell$. |
| **Token predictability (13 descriptors)** | |
| Conditional entropy, orders 1-4 | $\mathcal{S}_k = \mathcal{S}(x_t \mid x_{t-k}, \ldots, x_{t-1})$ for $k = 1, \ldots, 4$; four descriptors. |
| Redundancy, orders 1-4 | $1 - \mathcal{S}_k/\mathcal{S}_0$ for $k = 1, \ldots, 4$; four descriptors. |
| Entropy gain, orders 1-4 | $\mathcal{S}_0 - \mathcal{S}_k$ for $k = 1, \ldots, 4$; four descriptors. |
| Entropy-decay slope | The ordinary-least-squares slope $s_{\mathcal{S}}$ in $\mathcal{S}_k = a_{\mathcal{S}} + s_{\mathcal{S}} k$ over $k = 0, \ldots, 4$. |

**Table S7 | Token entropy by conditioning order across the 10,068-book natural corpus.** Order-$k$ conditional entropy $\mathcal{S}_k$ in bits per analysis token, computed as in section S2.2.4; order zero is the context-free token entropy. Entries are statistics of the per-book values over the 10,068 books. The order-zero row is the value produced within the token-predictability computation; the separately computed $\mathcal{S}$ of section S2.2.2 agrees with it to 9.02 bits in the mean.

| Conditioning order $k$ | Mean | Median | SD |
| --- | --- | --- | --- |
| 0 (context-free) | 9.02 | 9.05 | 0.34 |
| 1 | 4.48 | 4.49 | 0.26 |
| 2 | 2.21 | 2.18 | 0.19 |
| 3 | 0.96 | 0.94 | 0.17 |
| 4 | 0.35 | 0.33 | 0.12 |

**Table S8 | Multi-scale character windows used for the semantic-coherence analysis.**

| Scale | Window | ≈ GPT-4 tokens | ≈ words | Approximate unit |
| --- | --- | --- | --- | --- |
| W2k | 2,048 characters | ≈ 512 | ≈ 400 | ~6 paragraphs |
| W8k | 8,000 characters | ≈ 2,000 | ≈ 1,600 | a scene |
| W40k | 40,000 characters | ≈ 10,000 | ≈ 8,000 | ~2–3 chapters |